\documentclass{article}
\usepackage{spconf,amsmath,graphicx,hyperref}
\usepackage{cite}
\usepackage{amsmath,amssymb,amsfonts}
\usepackage{algorithmic}
\usepackage{graphicx}
\usepackage{textcomp}
\usepackage{xcolor}

\usepackage{hyperref}       
\usepackage{url}            
\usepackage{booktabs}       
\usepackage{amsfonts}       
\usepackage{nicefrac}       
\usepackage{microtype}      
\usepackage{xcolor}         
\usepackage{graphicx}
\usepackage{amsmath}
\usepackage{amssymb}
\usepackage{mathtools}
\usepackage{amsthm}
\usepackage{algorithmic}
\usepackage{algorithm}
\usepackage{wrapfig}

\title{WD-Mamba: A W-Mamba Diffusion Model for
Enhancing Image Synthesis}
\name{\begin{tabular}{c}
Lakshmikar Reddy Polamreddy$^{1}$ \quad
Jialu Li$^{2}$ \quad
Junhui Li$^{3}$ \quad
Youshan Zhang$^{4*}$
\end{tabular}\thanks{This research was funded by the research
project of Chuzhou University (Grant No. 2025qd36).}}

\address{
$^{1}$PhD in Mathematics, Yeshiva University, New York, USA\\
$^{2}$Department of Electrical and Computer Engineering, Boston University, Boston, USA\\
$^{3}$Department of Electrical and Computer Engineering, University of Science and Technology Liaoning,  China\\
$^{4*}$School of Artificial Intelligence, Chuzhou University, Anhui, China, Corresponding Author\\
lpolamre@mail.yu.edu, jli21@bu.edu, junhui.li@ustl.edu.cn, and youshan\_zhang@chzu.edu.cn
}

\begin{document}
%
\maketitle
\begin{abstract}
State Space Models (SSMs) have recently been integrated into diffusion models to enhance efficiency, yet challenges persist in balancing expressiveness with computational demands, particularly for high-resolution image synthesis. We introduce \textbf{WD-Mamba}, a novel W-shape Mamba diffusion model that incorporates three key innovations to advance the field. First, \textbf{WD-Mamba} leverages the structured efficiency of Mamba blocks within a W-shaped (W-Net) architecture, enabling the capture of both local and global dependencies across image scales, enhancing feature representation and spatial continuity. Second, we propose \textbf{spiral scan patterns} for Mamba blocks, an innovative approach to feature processing, to improve the diversity and spatial coherence of learned representations. Lastly, we introduce a novel \textbf{synchronization loss}, which combines magnitude alignment and directional consistency to optimize noise prediction during the diffusion process. Together, these advancements position our WD-Mamba as a state-of-the-art solution for efficient and high-quality image synthesis, bridging the gap between computational efficiency and model expressiveness in diffusion-based generative modeling. The source code is available at \url{https://github.com/YSZ-by/WD-Mamba}.
\end{abstract}

\section{Introduction}
Recently, diffusion models have emerged as a powerful tool for high-quality image generation, offering notable advantages over generative adversarial networks (GANs) in generating realistic and detailed images across various domains~\cite{ho2020denoising, dhariwal2021diffusion, rombach2022high, polamreddy2025deficit}. The backbone architectures of these models have evolved significantly, moving from the widely adopted U-Net structure to transformer-based models. In contrast to convolutional neural networks (CNNs), the key advantage of Vision Transformers (ViTs)~\cite{dosovitskiy2020image} lies in their ability to provide each image patch with context that is dependent on both the data and the specific patch, due to the self-attention mechanism~\cite{vaswani2017attention}. Another strength of ViTs is their modality-agnostic nature, as they treat an image as a sequence of patches without relying on 2D inductive biases, making them a preferred choice for multimodal tasks. However, despite the remarkable capacity of transformers to model complex data structures, their quadratic complexity in terms of token interactions poses a significant challenge, especially for high-resolution image synthesis~\cite{li2023dpatd,polamreddy2025leapfrog}. This computational demand has driven a search for alternative backbones that offer both efficiency and expressive power.

State space models have recently garnered attention as an efficient solution to high-resolution generation tasks. Originally designed for sequence modeling, SSM-based backbones, such as Mamba, provide a promising alternative due to their linear scaling with the number of tokens, addressing the limitations of transformers in handling high-dimensional data~\cite{gu2021efficiently, gu2021combining, gupta2022diagonal,ramisetty2025optimizing,polamreddy2026mednet}. Mamba~\cite{gu2023mamba} has demonstrated considerable success across various modalities, including language, audio, and genomics, by efficiently capturing long-range dependencies. However, adapting SSM-based architectures to image generation presents unique challenges. Images require two-dimensional spatial continuity, which is difficult to maintain in a sequential model like Mamba. Previous approaches have experimented with adapting 1-D SSMs for 2-D image data, but often encounter limitations in preserving spatial coherence across both local and global image regions~\cite{baron20232, li2022makes,wang2026hip}.

In this paper, we introduce the WD-Mamba, a versatile and efficient network designed to address the aforementioned limitations. Inspired by the ViT and Mamba models, WD-Mamba integrates a hybrid structure that combines the strengths of both convolutional and mechanisms to effectively capture localized fine-grained features and long-range dependencies. 

\begin{figure*}[h!]
\begin{center}
\includegraphics[width=0.9\textwidth]{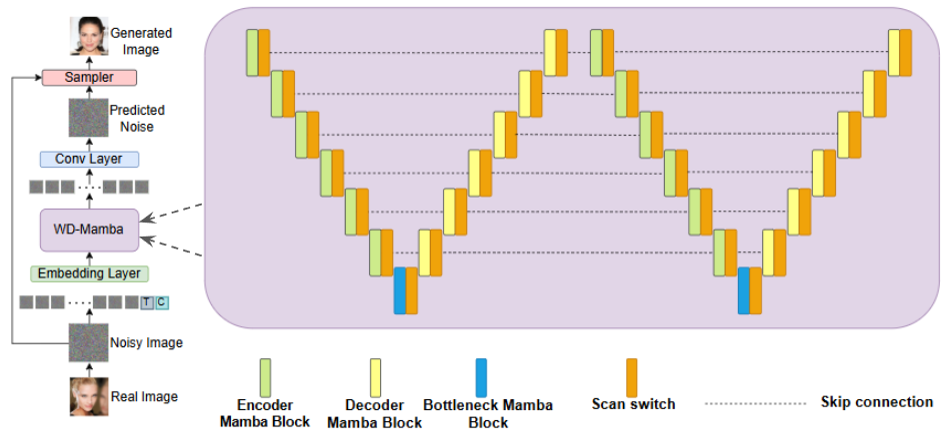}
\end{center}
\vspace{-0.3cm}
\caption{The left section illustrates the overall generative process from a real image. The right section shows the WD-Mamba encoder-decoder architecture.}
\label{fig:flowchart}
\end{figure*}

\begin{figure}[h!]
\begin{center}
\includegraphics[width=0.5\textwidth]{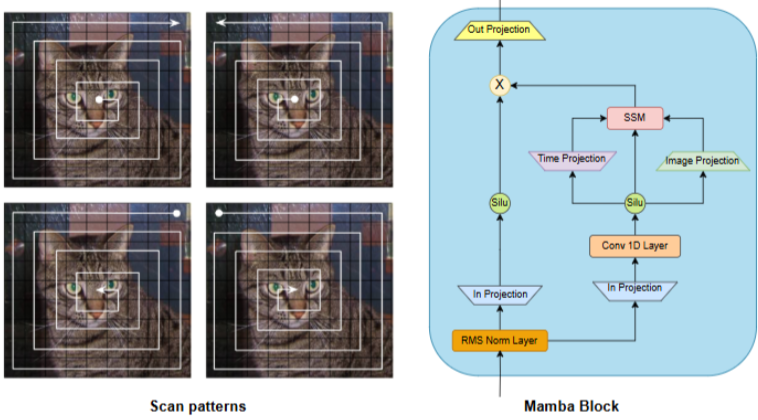}
\end{center}
\vspace{-0.3cm}
\caption{ The left highlights the spiral scan patterns, while the bottom right details the core Mamba block. }
\label{fig:flowchart2}
\vspace{-0.6cm}
\end{figure}

In this work, we present three key contributions that advance the field of generative modeling:

\noindent 1. \textbf{W-Net Architecture}: WD-Mamba leverages the structured efficiency of Mamba blocks within a W-shaped architecture, enabling the capture of both local and global dependencies, which enhances feature representation and spatial continuity.
    
\noindent 2. \textbf{Spiral Scan Patterns}: We introduce innovative multi-dimensional spiral scan patterns for Mamba blocks, to improve the diversity and spatial coherence of the learned features.
    
\noindent 3. \textbf{Synchronization Loss}: We propose a novel synchronization loss, combining magnitude and directional consistency to optimize noise prediction, further enhancing the quality of generated images.

Extensive experiments on six benchmark datasets- ImageNet~\cite{deng2009imagenet}, Celeba-HQ~\cite{karras2017progressive}, FFHQ~\cite{karras2019style}, CIFAR10~\cite{krizhevsky2009learning}, LSUN Bedrooms~\cite{yu2015lsun}, and LSUN Churches~\cite{yu2015lsun}-demonstrate that WD-Mamba achieves state-of-the-art results. 

\section{Methods}

\subsection{Overall Pipeline for Image Generation}
Figs.~\ref{fig:flowchart} and ~\ref{fig:flowchart2} illustrate the overall architecture of our proposed WD-Mamba. The process begins with a real image, which undergoes a noise-adding step, transforming it into a noisy image. This noisy image is then passed through an embedding layer, which encodes it into a structured representation. The encoded representation is processed by WD-Mamba, a sequence model that refines the noisy image representation. The output from WD-Mamba is further processed through a convolutional layer, extracting meaningful spatial features. The model then predicts the noise component, which is used by the sampler to iteratively denoise the image, eventually producing a generated image that closely resembles real data. 

\noindent\textbf{Input and Embedding}: After the noisy image is obtained, it is divided into smaller patches, capturing essential spatial information from local regions. 
Each patch undergoes a convolutional embedding transformation, followed by RMSNorm, where spatial and positional details are encoded to create a feature-rich representation of each patch. 
The output \(x\), from these transformations, can be defined as:
\begin{equation}
x = \text{RMSNorm}(\text{Conv2D}(\text{P}(\mathcal{N}(I)) + T + C)),
\label{eq:x_out}
\end{equation}
where 
\(I\) is the input image,  
\(\mathcal{N}(I)\) is the noisy image obtained from the input image as part of the diffusion process,  
\(\text{P}(\cdot)\) represents the operation that divides the noisy image into patches,  
\(T\) is the time token,  
\(C\) is the class token,   
\(\text{Conv2D}(\cdot)\) is the 2D convolution operation applied to the enriched patches for embedding transformation, and
\(\text{RMSNorm}(\cdot)\) denotes the Root Mean Square Normalization applied over the output of the convolution.

\subsection{WD-Mamba Model Architecture}
Our proposed WD-Mamba model advances State Space Models for high-resolution image synthesis by integrating the selective scan mechanism for global context with local feature extraction for fine-grained details. 
It begins with a linear layer for feature transformation, followed by a Structured State Space Model (SSM)~\cite{gu2023modeling, gu2023mamba} to capture sequential dependencies. A Conv 1D layer enhances spatial feature extraction, while additional linear layers refine the transformed features. A final normalization layer stabilizes feature values for improved training. By stacking multiple Mamba blocks within the Mamba Encoders and Decoders, the model iteratively enhances representations, effectively predicting noise and improving generative performance.

\noindent\textbf{Mamba Encoders}: This architecture features two Mamba encoders, each comprising six Mamba blocks that progressively refine embedded patches. The first encoder extracts hierarchical features, capturing low- to mid-level patterns, while skip connections link the encoders to the decoders, preserving fine-grained details. The first encoder's output is passed to both the first decoder and the second encoder, which further processes the features into more abstract representations. The dual-encoder design can capture both local and global structures for comprehensive feature representation.

We represent the first encoder ($E_1$) and the second encoder ($E_2$) blocks as
\begin{equation}
E_1(x) = f_6 \circ f_5 \circ f_4 \circ f_3 \circ f_2 \circ f_1(x),
\end{equation}
\begin{equation}
E_2(D_1, s_{dec\_1}) = f_{12} \circ f_{11} \circ f_{10} \circ f_9 \circ f_8 \circ f_7(D_1 + s_{dec\_1}),
\label{eq:3}
\end{equation}
where $f_1, f_2, \ldots, f_6$ are the Mamba blocks in the first encoder, $f_7, f_8, \ldots, f_{12}$ are the Mamba blocks in the second encoder, $s_{dec\_1}$ represents the skip connections from the first decoder block.

\noindent\textbf{Mamba Decoders}: The decoding phase also consists of two stages, each comprising six Mamba blocks, that progressively refine the feature map toward the final output. The first decoder processes the output of the first encoder, integrating detailed information via skip connections to enhance reconstruction quality. It refines the feature map, passing it to the second encoder for further abstraction. The second decoder processes the output of the second encoder, combining deeply abstracted features with skip-connected details to generate a comprehensive reconstruction. A final transformation layer predicts the noise, critical for guiding image synthesis and ensuring high-quality, realistic outputs in the diffusion process.

We define the first decoder ($D_1$) and the second decoder ($D_2$) blocks as
\begin{equation}
D_1(E_1, s_{enc\_1}) = g_1 \circ g_2 \circ g_3 \circ g_4 \circ g_5 \circ g_6(E_1 + s_{enc\_1}),
\end{equation}
\begin{equation}
D_2(E_2, s_{enc\_2}) = g_7 \circ g_8 \circ g_9 \circ g_{10} \circ g_{11} \circ g_{12}(E_2 + s_{enc\_2}),
\end{equation}

where $g_1, g_2, \ldots, g_6$ are the Mamba blocks in the first decoder, $g_7, g_8, \ldots, g_12$ are the Mamba blocks in the second decoder, $s_{enc\_1}$ represents the skip connections between the first encoder blocks, and $s_{enc\_2}$ represents the skip connections from the second encoder block.

Therefore, the architecture described here consists of a sequence of operations where the input is passed through encoder and decoder blocks. The input $x$ is first passed through the first encoder $E_1$, then through the first decoder $D_1$, followed by the second encoder $E_2$, and finally through the second decoder $D_2$. Thus, the output of this architecture $\hat{y}$ is shown as follows:

\begin{equation}
\hat{y} = D_2 \left( E_2 \left( D_1 \left( E_1(x) + s_{dec_1} \right) + s_{enc_2} \right) + s_{enc_1} \right)
\end{equation}

The following algorithm describes how our WD-Mamba works to predict noise effectively.

\begin{algorithm}[H]
\caption{Image Generation with WD-Mamba Model}
\label{alg:wd-mamba}

\textbf{Input:} Training images $\{x_i\}$, noisy image $y$, true noise $\epsilon_i$ \\
\textbf{Output:} Predicted noise $\epsilon_{\text{pred}}$, Generated image

\begin{algorithmic}[1]
\FOR{each training iteration}
    \STATE Sample a batch of images $\{x_i\}$
    \STATE Generate noisy patches $P$ from $x_i$
    \STATE Compute input embedding as shown in Eq.~\ref{eq:3}:
    \STATE \hspace{1em} $x \gets \textsc{Embed}(P, T, C)$
    
    \FOR{each stage in \{Encoder, Bottleneck, Decoder\}}
        \FOR{each Mamba block}
            \STATE $x' \gets \textsc{MambaBlock}(x)$
        \ENDFOR
    \ENDFOR
    
    \STATE Obtain W-Net output: $\hat{y}$
    \STATE Predict noise: $\epsilon_{\text{pred}} \gets \text{Conv2D}(\hat{y})$
    
    \STATE Compute synchronization loss as shown in Eq.~\ref{eq:l_sync}:
    \STATE \hspace{1em} $\mathcal{L}_{\text{sync}} = \alpha \mathcal{L}_{\text{mag}}(\epsilon_i, \epsilon_{\text{pred}}) + \beta \mathcal{L}_{\text{dir}}(\epsilon_i, \epsilon_{\text{pred}})$
    
    \STATE Update model parameters
\ENDFOR

\STATE Sampler substracts Predicted noise from noisy image:
\STATE Generated image $\gets (y - \epsilon_{\text{pred}})$

\end{algorithmic}
\end{algorithm}

\subsection{Spiral Scan Patterns} The spiral scan pattern, starting from the center and expanding outward in both clockwise and counterclockwise directions, ensures efficient traversal of image features by naturally capturing both localized details and global context across the entire image. This pattern prioritizes central regions, where critical features often reside, while seamlessly connecting distant patches to reduce information gaps common in traditional row-by-row or column-by-column scans. To further enhance feature extraction, each Mamba block adopts a specific scanning pattern. The first block begins with a spiral-out clockwise pattern, expanding outward from the center, followed by a spiral-in counterclockwise pattern that contracts inward. Next, a spiral-out counterclockwise pattern further expands outward, and finally, a spiral-in clockwise pattern completes the traversal by contracting inward. By looping through these four patterns across Mamba blocks, the framework ensures diverse perspectives and robust feature aggregation, enabling comprehensive image analysis.

\subsection{Synchronization Loss }
The proposed \textbf{Synchronization Loss} combines \textit{Magnitude Loss} and \textit{Directional Loss} to align both the scale and orientation of the predicted noise with the true noise vector, leading to faster convergence.

\noindent\textit{Magnitude Loss (\(\mathcal{L}_{\text{mag}}\))}: This evaluates the squared difference between the predicted noise \(\epsilon_{\text{pred}}\) and true noise \(\epsilon\), ensuring similar scale:
\begin{equation}
\mathcal{L}_{\text{mag}} = \frac{1}{N} \sum_{i=1}^N  \| \epsilon_i - \epsilon_{\text{pred}, i} \|^2,
\end{equation}
where \(N\) is the number of elements and \(\|\cdot\|^2\) is the squared \(L_2\)-norm.

\noindent\textit{Directional Loss (\(\mathcal{L}_{\text{dir}}\))}: This ensures alignment of the predicted and true noise vectors using cosine similarity:
\begin{equation}
\mathcal{L}_{\text{dir}} = 1 - \frac{\epsilon \cdot \epsilon_{\text{pred}}}{\|\epsilon\| \|\epsilon_{\text{pred}}\|}.
\end{equation}

The synchronization loss is given the sum of these two components:
\begin{equation}
\mathcal{L}_{\text{sync}} = \alpha \cdot \mathcal{L}_{\text{mag}} + \beta \cdot \mathcal{L}_{\text{dir}},
\label{eq:l_sync}
\end{equation}
where \(\alpha\) and \(\beta\) are the weighting factors to balance the contributions of the two losses. We use $\alpha = \beta = 0.5$ , with values chosen from $[0,1]$.

\begin{figure}[h]
\begin{center}
\includegraphics[width=0.5\textwidth]{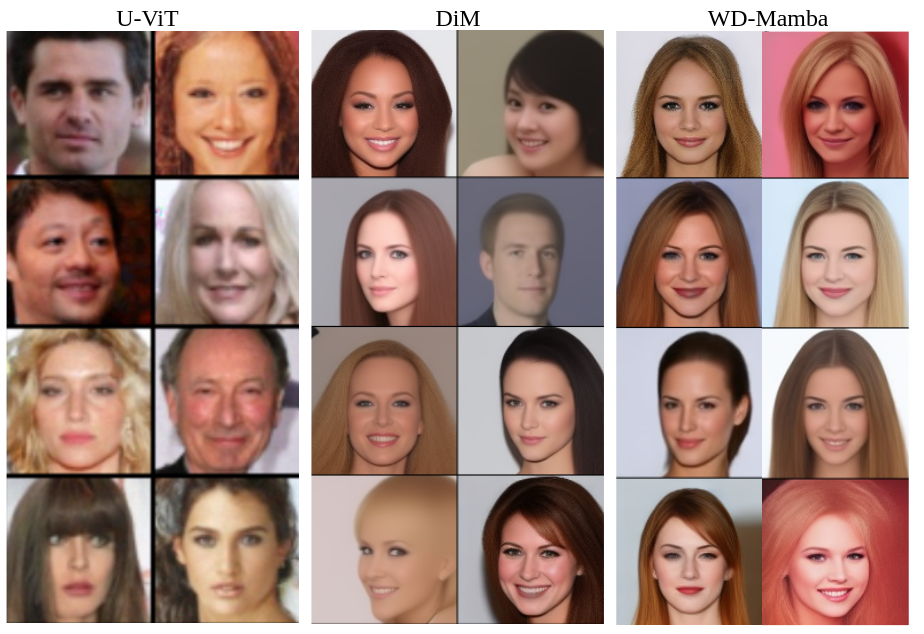}
\end{center}
\vspace{-0.3cm}
\caption{Comparison of WD-Mamba generated images of 256$\times$256 resolution on Celeba-HQ dataset~\cite{karras2017progressive} with U-ViT and DiM models after training for 100K iterations. }
\label{fig:celeb_comp}
\vspace{-0.3cm}
\end{figure}

\section{Experiments}

\textbf{Implementation details.}
In our experiments, we utilize ImageNet~\cite{deng2009imagenet}, Celeba-HQ~\cite{karras2017progressive}, FFHQ~\cite{karras2019style}, LSUN Bedrooms~\cite{yu2015lsun}, and LSUN Churches~\cite{yu2015lsun}, and CIFAR10~\cite{krizhevsky2009learning}  datasets. We trained the WD-Mamba model for 100K iterations on all datasets except CIFAR10, where the model was trained for 200K iterations. A batch size of 128 was used, utilizing 2 A100 GPUs. We employed the DDPM scheduler~\cite{ho2020denoising}, a pre-trained image autoencoder~\cite{kingma2013auto}, and DPM-Solver~\cite{lu2022fast}. The learning rate was set to \(2 \times 10^{-4}\), and we employed the Adam optimizer along with EMA (Exponential Moving Average) with a decay rate of 0.9999. We set \(\alpha = 0.5\) and \(\beta = 0.5\) to equally balance the contributions of the magnitude and the direction loss components in the synchronization loss.

\begin{table}[h!]
  \caption{Comparison of FID metrics achieved by WD-Mamba and state-of-the-art methods after training for 100K iterations. Results marked with $*$ are sourced from their respective papers, while those marked with $**$ are reproduced in our research.}
\vspace{0.1cm}
  \label{tab:fid}
  \centering
  \setlength{\tabcolsep}{+2.5mm}{\begin{tabular}{llllll}
    \toprule
    Dataset & Model & FID  \\
    \hline
    ImageNet & U-ViT~\cite{bao2023all}$*$  & 2.29   \\
    & DIFFUSSM~\cite{yan2024diffusion}$*$  & 2.28  \\
    & DiT~\cite{peebles2023scalable}$*$  & 2.27 \\
    & DiM~\cite{teng2024dim}$*$  & 2.21 \\
    & LDM~\cite{rombach2022high}$*$  & 3.60 \\
    & \textbf{WD-Mamba}$*$ & \textbf{2.18} \\  
    \hline
    Celeba-HQ & DiT~\cite{peebles2023scalable}$*$ & 14.64 \\
    & U-ViT~\cite{bao2023all}$*$ &  14.50 \\
    & Zigma~\cite{hu2025zigma}$*$ & 14.27 \\
    & DiM~\cite{teng2024dim}$**$ &  6.42 \\
    & LDM~\cite{rombach2022high}$*$  &  5.11   \\
    & \textbf{WD-Mamba}$**$ &  \textbf{3.52 }\\  
    \hline
    FFHQ  & ImageBART~\cite{esser2021imagebart}$*$  &  9.57  &   \\
    & UDM~\cite{Kim2021ScoreMM}$*$ & 5.54 \\
    & LDM~\cite{rombach2022high}$*$  &  4.98  &   \\
    & StyleGAN~\cite{karras2019style}$*$ & 4.16 \\
    & \textbf{WD-Mamba}$**$  &  \textbf{3.61 }\\  
    \hline
    LSUN-Bedrooms & ImageBART~\cite{esser2021imagebart}$*$ &  5.51 \\  & DDPM~\cite{ho2020denoising}$*$ &  4.90   \\
    & UDM~\cite{Kim2021ScoreMM}$*$ & 4.57 \\
    & DIFFUSSM~\cite{yan2024diffusion}$*$ &  3.02  \\
    & LDM~\cite{rombach2022high}$*$ &  2.95  \\    
    & \textbf{WD-Mamba}$**$ &  \textbf{2.90} \\   
    \hline
    LSUN-Churches  & DDPM~\cite{ho2020denoising}$*$ &  7.89  \\
    & ImageBART~\cite{esser2021imagebart}$*$ & 7.32 \\
    & LDM~\cite{rombach2022high}$*$ &  4.02 \\
    & DIFFUSSM~\cite{yan2024diffusion}$*$ &  3.94  \\
    & \textbf{WD-Mamba}$**$  &  \textbf{3.36} \\    
    \hline
    CIFAR10 & DDPM~\cite{ho2020denoising}$*$ &  3.17  \\
    & U-ViT~\cite{bao2023all}$*$ & 3.11 \\
    & DiM~\cite{teng2024dim}$*$ &  2.92 \\
    & IDDPM~\cite{nichol2021improved}$*$ & 2.90 \\
    & \textbf{WD-Mamba}$**$  &  \textbf{2.63} \\    
    \hline    
  \end{tabular}}
  \vspace{-0.3cm}
\end{table}

\textbf{Results.} Fig.~\ref{fig:celeb_comp} provides a visual comparison of images generated by three different models—U-ViT, DiM, and WD-Mamba—after 100K training iterations on the Celeba-HQ dataset~\cite{karras2017progressive}. The WD-Mamba model distinctly outperforms the other two models, producing images with finer details, improved facial features, and more realistic textures. 
Table~\ref{tab:fid} provides a comprehensive comparison of the Fréchet Inception Distance (FID) scores of WD-Mamba against state-of-the-art generative models across six benchmark datasets: ImageNet, CelebA-HQ, FFHQ, LSUN Bedrooms, LSUN Churches, and CIFAR10. These datasets cover diverse image domains, with ImageNet, CelebA-HQ, FFHQ, LSUN Bedrooms, and LSUN Churches evaluated at a 256×256 resolution after training for 100K iterations, while CIFAR10 is assessed at a 32×32 resolution after 200K iterations. WD-Mamba consistently achieves lower FID scores, reflecting its superior ability to generate high-quality images with better perceptual fidelity.  
 On ImageNet dataset, WD-Mamba achieves a competitive FID of 2.25, outperforming LDM (3.60) and closely matching DiM (2.21), DiT (2.27), DIFFUSSM (2.28), and U-ViT (2.29). On CelebA-HQ, WD-Mamba attains an FID of 3.52, outperforming LDM (5.11) and significantly surpassing DiM (6.42), U-ViT (14.50), DiT (14.64), and Zigma (14.27). On FFHQ, WD-Mamba achieves an FID of 3.61, improving upon StyleGAN (4.16) and other models. For LSUN Bedrooms, WD-Mamba scores the best FID of 2.90, surpassing LDM (2.95) and other models. On CIFAR10, WD-Mamba achieves 2.63, outperforming IDDPM (2.90), DiM (2.92), U-ViT (3.11), and DDPM (3.17). For LSUN Churches, WD-Mamba scores 4.33, trailing behind DIFFUSSM (3.94) and LDM (4.02). These results demonstrate WD-Mamba’s superior generative performance across most datasets, producing high-quality images with improved perceptual fidelity. WD-Mamba also demonstrates strong mode coverage, as reflected by its competitive scores on metrics such as Precision and Recall. 


\begin{table}[h]
\scriptsize
\centering
\setlength{\tabcolsep}{3pt}
\caption{Comparison of different models. Reported metrics include: model parameters (M), GPU memory consumption (GB), computational cost (GFLOPs), training speed (s/iter), and inference speed (s/1000 samples).}
\label{tab:flops}
\begin{tabular*}{\columnwidth}{@{\extracolsep{\fill}}llllll@{}}
\hline
\textbf{Model} & \textbf{Params} & \textbf{GPU Mem.} & \textbf{GFLOPs} & \textbf{Train Speed} & \textbf{Inf. Speed} \\
\hline
U-ViT-H/2      & 501   & 39.5  & 133 & 2.5  & 510 \\
DiT-XL/2       & 675   & 196   & 119 & 3.9  & 980 \\
DiM-Huge       & 860   & --    & 210 & --   & --  \\
DiffuSSM-XL    & 660   & --    & 280 & --   & --  \\
LDM-4          & 400   & --    & 104 & --   & --  \\
WD-Mamba       & 462   & 67    & 106 & 2.9  & 750 \\
\hline
\end{tabular*}
\vspace{-4mm}
\end{table}

\begin{figure}[h]
\begin{center}
\includegraphics[width=0.5\textwidth]{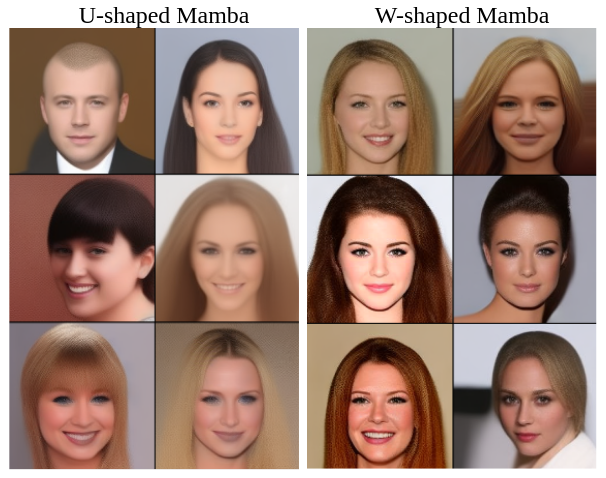}
\end{center}
\vspace{-3mm}
\caption{Comparison of U-shaped Mamba and W-shaped Mamba generated images on the Celeba-HQ dataset after training for 100K iterations. }
\label{fig:uandw}
\vspace{-3mm}
\end{figure}

 \noindent\textbf{GFLOPs and wall-clock speed comparison. }
Table~\ref{tab:flops} presents a detailed comparison of compute and efficiency metrics for generating 256×256 images. All evaluations are conducted on $2\times$ A100 GPUs with a batch size of 128. Notably, DiT-XL/2 requires 3 GPUs due to its high memory consumption (196 GB), making it less efficient for limited hardware environments. We essentially compare our WD-Mamba model with U-ViT-H/2 and DiT-XL/2, both of which utilize flash attention mechanisms. Our WD-Mamba maintains lower GFLOPs and fewer parameters compared to these ViT and DiT models. Moreover, WD-Mamba achieves faster training and inference speeds compared to DiT, offering a strong balance between efficiency and performance.

 \noindent\\textbf{Ablation Studies.}Experimentally, we evaluate the impact of U-shaped and W-shaped Mamba on image quality using the CelebA-HQ dataset. Fig.~\ref{fig:uandw} shows that while U-shaped Mamba generates visually acceptable images, it struggles with details like hair texture, facial expressions, and lighting. In contrast, W-shaped Mamba produces higher-resolution images with sharper textures, more accurate facial features, and better lighting, demonstrating superior detail capture. Quantitative results further confirm this, with W-shaped Mamba achieving a lower FID score of 3.52 compared to 7.19 for U-shaped Mamba, indicating closer alignment with real image distributions.

\vspace{-3mm}

\vspace{-5mm}
\section{Conclusion}
In this work, we introduce WD-Mamba, a novel W-Net-based Mamba diffusion model that enhances image synthesis. Through the proposed structured Mamba blocks, spiral scan patterns, and a synchronization loss, WD-Mamba captures both local and global dependencies across image scales, improving feature representation, spatial coherence, and diversity in generated images. Extensive experiments on six datasets demonstrate that WD-Mamba achieves state-of-the-art results both qualitatively and quantitatively. We believe WD-Mamba serves as a scalable and flexible solution for a wide range of image generation tasks, with future extensions in other domains such as video generation.

\small
\bibliographystyle{IEEEbib}
\bibliography{strings,refs}

\end{document}